\documentclass{article}
\usepackage{spconf,graphicx,hyperref,comment,color}
\usepackage{amsmath,amsfonts,amssymb,amsthm}
\hypersetup{hidelinks}
\theoremstyle{plain}

\theoremstyle{definition}

\theoremstyle{remark}

\newtheorem*{theorem*}{Theorem}
\newtheorem*{lemma*}{Lemma}
\usepackage{enumitem}

\usepackage{xcolor,multirow,booktabs}
\usepackage{lineno,comment,float}
\newcommand{\ci}[2]{\ensuremath{[#1,\,#2]}}

\title{HOW MUCH GROUND TRUTH DOES A ZERO-COST PROXY NEED?\\
A BENCHMARK AND SPECIALIZATION STUDY FOR SPEECH ARCHITECTURES}

\name{
Naeem Shahabi Sani$^{\star}$ \qquad
Ferial Najiantabriz$^{\dagger}$ \qquad
Shayan Shafaei$^{\star}$ \qquad
Dean F. Hougen$^{\star}$
}

\address{
$^{\star}$ School of Computer Science, University of Oklahoma, Norman, OK, USA \\
$^{\dagger}$ School of Industrial and Systems Engineering, University of Oklahoma, Norman, OK, USA
}

\usepackage{fancyhdr}

\fancypagestyle{preprintfirst}{%
  \fancyhf{}%
  \fancyfoot[C]{%
    \parbox{\textwidth}{\centering\footnotesize\itshape
      This work has been submitted to the IEEE for possible publication. Copyright may be transferred without notice, after which this version may no longer be accessible.%
    }%
  }%
}

\begin{document}

\maketitle
\thispagestyle{preprintfirst}
\begin{abstract}
Zero-cost proxies rank untrained networks from a single forward/backward pass. But automatic proxy design has been studied primarily in vision.
We introduce SC-ZCP-Bench, a keyword-spotting proxy-evaluation benchmark with 1{,}000 trained DS-CNN- and TC-ResNet-style architectures and three seeds per evaluation architecture. We report what is, to our knowledge, the first test-retest noise ceiling for a speech NAS resource ($\rho=0.953$ \ci{0.922}{0.972} on the TC-ResNet-style family).
We ask how much in-domain ground truth is needed for automatic proxy specialization. Proxies evolved on vision only with genetic programming transfer weakly to the TC-ResNet-style family ($\rho=0.46\pm0.19$), while specialization with 50 speech models increases this to $0.70\pm0.06$.
Specialization does not surpass current rankers: \texttt{nwot} reaches $0.864$, while FLOPs has the highest point estimate, $0.879$ \ci{0.837}{0.910} (CI overlapping \texttt{nwot}'s), and lies $0.07$ \ci{0.04}{0.11} below the ceiling.
The protocol and success criteria were pre-registered, and the major results are reproduced on 550 additional architectures trained after the claims were fixed.
\end{abstract}

\section{Introduction}
\label{sec:intro}
Zero-cost (ZC) proxies estimate the post-training quality of an architecture
using a single forward/backward pass on the untrained network, without the
expense of training each candidate during neural architecture search (NAS)
\cite{mellor21,abdelfattah21}, but their reliability
on keyword spotting (KWS) architectures remains unclear. ZC proxies have also
been evaluated on the speech-recognition benchmark NAS-Bench-ASR
\cite{mehrotra21}, where most showed weak rank correlation with accuracy
\cite{abdelfattah21}. This matters for on-device KWS, where compact DS-CNN-style
depthwise-separable networks \cite{zhang17helloedge} and TC-ResNet-style
temporal-convolution networks \cite{choi19tcresnet} are widely used.
Previous KWS NAS studies, however, have relied on training-based
search \cite{veniat19sanas,zhang21kwsnas,peter22}. NAS-Bench-Suite-Zero
contains no audio task \cite{krishnakumar22}. NAS-Bench-ASR
\cite{mehrotra21} does not report a test--retest noise ceiling, making it
difficult to quantify how much headroom remains for a proxy. Automatic
proxy design \cite{akhauri22,cortes24green} and learned proxy
ensembles \cite{cortes25factory} have been evaluated on benchmarks
with abundant ground truth. Specializing them to speech
requires trained in-domain architectures, partially reintroducing the cost
that ZC proxies seek to avoid. We study how much target-domain ground truth
specialization requires by measuring proxy quality across increasing speech
ground-truth budgets. To our knowledge, this specialization curve has not
previously been measured for speech architectures. We make four contributions.
\begin{enumerate}[label=(\arabic*), leftmargin=*, nosep, topsep=0pt]
\item \textbf{Speech Commands Zero-Cost Proxy Benchmark (SC-ZCP-Bench)}.
We provide a reproducible benchmark of 1{,}000 architectures from two
keyword-spotting (KWS) families on Speech Commands v2 \cite{warden18}.
It includes 2{,}600 training runs and three seeds per evaluation architecture
and, to our knowledge, provides the first reported test--retest noise ceiling
for a speech NAS resource. The grammars, training recipe, per-model logs,
and code are available at
\href{https://github.com/naeemshb/sc-zcp-bench}{GitHub}.

\item \textbf{A specialization learning curve for automatically evolved
proxies}. We evaluate speech ground-truth budgets
$N\in\{0,25,50,100,200,300\}$ on architectures never used for fitting.
Most of the specialization gain is recovered by $N{=}50$, with no further
resolved improvement at $N{=}300$.

\item \textbf{Cross-modality and cross-family transfer analyses}.
We evaluate transfer across modalities and architecture families, including
the external NinaPro reference \cite{krishnakumar22}.

\item \textbf{A quantified headroom result on TC-ResNet-style KWS}.
FLOPs has the highest point estimate
($0.879$ \ci{0.837}{0.910}, CI overlapping \texttt{nwot}'s) but
remains $0.07$ \ci{0.04}{0.11} below the measured noise ceiling.
The pre-registered criterion required evolved proxies to exceed
\#params with CI separation; this criterion was not met.
The main findings replicate on 550 additional architectures sampled after
the claims were fixed.

\end{enumerate}

\section{SC-ZCP-Bench}
\label{sec:bench}

\textbf{Design.}
SC-ZCP-Bench uses Speech Commands v2 (12 classes) and two seeded KWS
grammars: Space A, DS-CNN-style 2D depthwise-separable stacks
(250 architectures: 200 specialization + 50 sealed test), and Space B,
TC-ResNet-style temporal-convolution residual stacks
(200 evaluation-only architectures). An additional 550 architectures
(250 A, 300 B) were sampled after the claims froze, with the same grammars
and recipe, for replication; Sec.~\ref{sec:method} describes the
pre-registered reuse of 100 additional Space-A replication architectures for the
$N=300$ fit. Official validation/test lists are used with ${\sim}10\%$
unknown and ${\sim}10\%$ silence. All models use a frozen recipe:
$40\times101$ log-mel inputs, Adam ($3\times10^{-3}$), batch 128,
cosine scheduling, $\leq15$ epochs, patience 3, and a fixed stratified
10k-clip training subsample.
A heavier-recipe check on 50 Space-B architectures preserved the ranking
within test-retest noise ($\rho=0.907$ \ci{0.809}{0.958} vs. $0.909$
seed-to-seed on the same 50).

\textbf{Discriminative spread.}
To avoid a saturated benchmark, the grammars include deliberately
quality-degrading choices, including spatially blind $1\times1$ kernels
and aggressive temporal striding. This yields accuracy ranges of
27.9--94.6\% on Space A and 58.0--94.7\% on Space B.
Because these choices can also reduce compute, we explicitly control for
the resulting capacity-quality coupling using within-FLOPs analyses in
Sec.~\ref{sec:results}.

\textbf{Measured noise ceiling.}
Every evaluation architecture was trained under two additional seeds.
Seeds 1--2 are used only to estimate test-retest reliability; all proxy
correlations retain seed-0 accuracy as ground truth. The resulting
Spearman ceiling is $0.953$ \ci{0.922}{0.972} on Space B and
$0.970$ \ci{0.940}{0.980} on A-test. Since the seeds vary initialization
and minibatch order while data splits and features remain fixed, this is
a reliability estimate an approximate, not strict, upper bound on
single-seed proxy-accuracy correlation. Ranker-to-ceiling gaps are
estimated by paired bootstrap over the same architectures.

\section{Specialization protocol}
\label{sec:method}

\textbf{Statistics and terminals.}
For each architecture, one forward/backward pass on a fixed minibatch
(batch 8, fixed seed, cross-entropy loss, CPU) caches per-layer weights,
gradients, and activations. Speech-specific terminals additionally include
time-axis activation statistics and matched-noise counterparts of the
activation, gradient, and time-axis statistics.

 \textbf{Fixed rankers and cost.}
We compare evolved proxies with eleven fixed rankers. SNIP
\cite{lee19snip} measures connection sensitivity, GraSP
\cite{wang20grasp} gradient-flow preservation, Fisher \cite{turner20}
activation-gradient sensitivity, SynFlow \cite{tanaka20} data-free
synaptic flow, and grad-norm \cite{abdelfattah21} gradient magnitude.
NASWOT/\texttt{nwot} \cite{mellor21} measures activation-pattern diversity,
and Zen-score \cite{lin21zen} random-input expressivity.
\texttt{l2\_norm} and \texttt{plain} \cite{abdelfattah21,krishnakumar22} use weight
magnitude and weight--gradient products; \#params and FLOPs are complexity
statistics \cite{krishnakumar22}. Our FLOPs baseline counts multiply–accumulates (MACs) in convolutional and linear layers; the two-FLOPs-per-MAC convention would rescale every value by a constant and leave all rank-based results unchanged. On our laptop CPU, these fixed rankers
cost $\leq71$\,ms per architecture, while evolved-proxy statistics cost
$9$--$50$\,ms; training takes a median $17.7$\,s. Evolved proxies also
require $N$ trained specialization models and a genetic programming (GP) search
($7$--$26$\,s per seed for $N=25$--$200$).

\textbf{Typed GP.}
Proxy formulas are typed trees over these terminals, elementwise operators,
tensor$\to$scalar reductions, and cross-layer aggregations; ill-formed
programs are rejected. Budgets
$N\in\{0,25,50,100,200,300\}$ use nested seeded-random chains from Space A
($N{=}0$ instead evolves on NAS-Bench-201 \cite{dong20nb201} with no speech
data). The $N{=}200$ chain exhausts the original specialization pool;
$N{=}300$ appends 100 second-replication Space-A architectures, which
therefore become fitting data and are excluded from its evaluation.
Each budget uses 10 evolution seeds (population 30, 15 generations, depth
limit 6, complexity penalty 0.002/node). Runs are cold- and warm-started,
except $N{=}0$ (vision-evolved only) and $N{=}300$ (cold-start only).
Fitness is penalized Spearman. For $N\ge100$, the first 80\% of the chain
is used for fitness and the remaining 20\% for elite selection; for
$N\le50$, where this would leave at most 10 validation architectures,
fitness and selection use the full chain with the complexity penalty as
regularization. Reported metrics are always computed on architectures not
used for fitting (Sec.~\ref{sec:bench}). Warm-starting gave no benefit.

\textbf{Sealed evaluation.}
No model or proxy was selected using
Space~B or A-test; each frozen pre-registered configuration was scored
once, with $N{=}300$ and an exploratory $N{=}100$ variant adding runs. ``Pre-registered'' denotes protocol and wording rules recorded in the
repository before the corresponding run. Correlations use
10{,}000-resample bootstrap CIs over architectures; evolved results also
report spread over 10 seeds. Paired comparisons use one-sided Wilcoxon
signed-rank tests across seeds.

\textbf{Implementation validation.}
Proxy implementations were matched against NAS-Bench-Suite-Zero scores on
500 NB201 architectures: 9/11 pass the predefined thresholds
(0.99 for \#params, FLOPs, and SynFlow; 0.90 for the others), and the gate caught a Zen-score implementation bug. The two misses, \texttt{grasp} and \texttt{plain},
self-correlate at only 0.77 and 0.30 across minibatches; we therefore retain
them as batch-unstable baselines on the frozen minibatch.

\section{Experiment}
\label{sec:results}
We evaluate how evolved proxies change with increasing in-domain
ground-truth budget and compare them with fixed ZC proxies and trivial
size/compute baselines. We then analyze noise-ceiling headroom,
family dependence, within-compute behavior, and cross-modality transfer.
\subsection{Specialization is real and cheap for evolved proxies}
\label{ssec:curve}
\begin{figure*}[t]
\begin{minipage}[b]{0.40\linewidth}
  \centering
  \includegraphics[width=\linewidth]{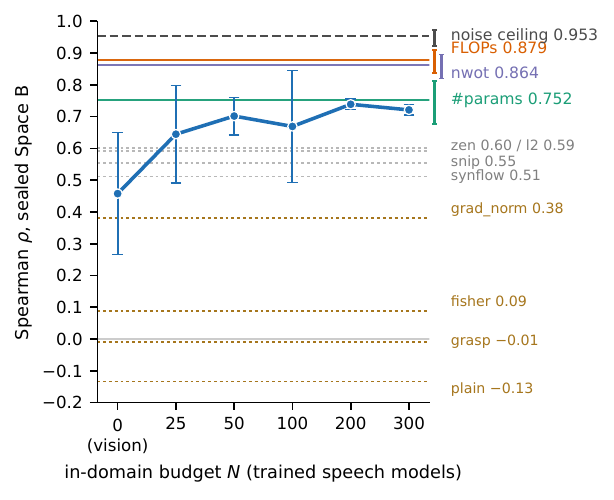}
  \centerline{\small (a)}
\end{minipage}
\hfill
\begin{minipage}[b]{0.40\linewidth}
  \centering
  \includegraphics[width=\linewidth]{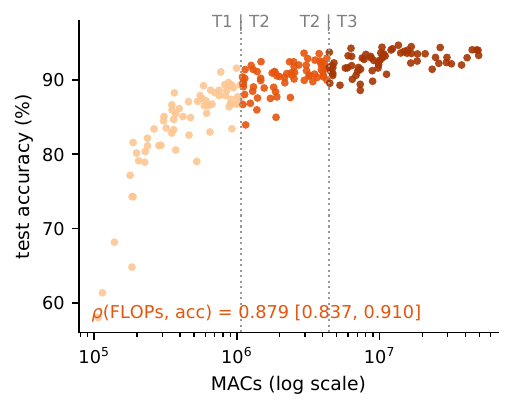}
  \centerline{\small (b)}
\end{minipage}
\caption{\footnotesize
(a) Specialization on sealed Space~B; evolved proxies are mean
$\pm1$ s.d. over 10 seeds. Horizontal lines show fixed rankers and the
test-retest noise ceiling; margin whiskers are 10k-bootstrap 95\% CIs.
(b) Space-B accuracy versus MACs; dotted lines mark FLOPs terciles, and
the bracket gives the 10k-bootstrap 95\% CI.}
\label{fig:curve}
\end{figure*}

Vision-evolved formulas transfer poorly to the temporal-convolution family:
$\rho=0.458\pm0.192$ at $N{=}0$ (Fig.~\ref{fig:curve}(a),
Table~\ref{tab:main}). Fifty in-domain models recover most of the gap
($0.702\pm0.060$, CI-separated from $N{=}0$; $\pm$ is seed s.d.,
separation refers to $t$-based 95\% seed intervals;
Fig.~\ref{fig:curve} draws $\pm1$ s.d.), and no later budget is
CI-separated from $N{=}50$ ($0.739\pm0.017$ at $N{=}200$,
$0.721\pm0.016$ at $N{=}300$). The $N{=}100$ point
($0.669\pm0.177$) is the first budget under the 80/20 selection regime of
Sec.~\ref{sec:method}, where elites are chosen on 20 validation
architectures; its wide spread, reproduced on replication
($0.646\pm0.226$), is consistent with that selection step being the noisy
one, so we read the curve as ``most of the gain by $N{=}50$,'' not as
monotone. Extending the chain past the pool with 100 replication
architectures ($N{=}300$) does not raise it: $0.721\pm0.016$ on Space~B
($0.715\pm0.018$ on the pooled replication), overlapping $N{=}200$
($t$-based seed intervals [0.71, 0.73] vs.\ [0.73, 0.75]).
The gain is not a terminal-availability artifact: the modal speech-evolved
formula (Table~\ref{tab:main}, $\dagger$) uses only weight terminals, which
the vision cache also provides. We scope this finding deliberately: the fixed, hand-designed \texttt{nwot} (vision-born, zero speech data)
transfers at 0.864 \ci{0.820}{0.895}, so poor zero-shot
transfer characterizes automatically designed proxies, not vision
proxies in general. For a practitioner adopting an evolved-proxy
pipeline in a new domain, the budget guidance is: first check whether
a fixed proxy transfers; if not, order fifty models rather than hundreds.

\begin{table}[htb]
  \centering\footnotesize\setlength{\tabcolsep}{3.5pt}
  \caption{Rank correlation with ground truth on sealed Space~B ($n{=}200$). Brackets: 10k-bootstrap 95\% CIs over architectures; $\pm$: standard deviation over 10 evolution seeds. Overlapping intervals are treated as unresolved.}
  \label{tab:main}
  \begin{tabular}{lcc}
    \toprule
    Ranker & $\rho$ & 95\% CI / spread \\
    \midrule
    Noise ceiling (test-retest, $n{=}200$) & 0.953 & \ci{0.922}{0.972} \\
    FLOPs (trivial)                   & 0.879 & \ci{0.837}{0.910} \\
    \texttt{nwot} (best fixed)        & 0.864 & \ci{0.820}{0.895} \\
    \#params (trivial)                & 0.752 & \ci{0.677}{0.813} \\
    Evolved consensus$^\dagger$       & 0.741 & \ci{0.663}{0.803} \\
    Evolved, $N{=}300$ (pool $+$ 100) & 0.721 & $\pm0.016$ \\
    Evolved, $N{=}200$                & 0.739 & $\pm0.017$ \\
    Evolved, $N{=}100$                & 0.669 & $\pm0.177$ \\
    Evolved, $N{=}50$                 & 0.702 & $\pm0.060$ \\
    Evolved, $N{=}25$                 & 0.645 & $\pm0.154$ \\
    Evolved, $N{=}0$ (vision-only)    & 0.458 & $\pm0.192$ \\
    zen / l2 / snip / synflow         & \multicolumn{2}{c}{0.60 / 0.59 / 0.55 / 0.51} \\
    grad\_n. / fisher / grasp / plain & \multicolumn{2}{c}{0.38 / 0.09 / $-$0.01 / $-$0.13} \\
    \bottomrule
  \end{tabular}\\[2pt]
  {\scriptsize $^\dagger$The modal $N{=}200$ formula, $\sum_\ell \|W_\ell\|_1$, reached independently by 6/10 seeds; selected by evolutionary convergence, no holdout peeking.}
\end{table}

\subsection{Nothing beats trivial compute on this space}
\label{ssec:ceiling}
On Space~B, FLOPs achieves a Spearman correlation of $0.879$
\ci{0.837}{0.910}, and remains strong on the pooled 300-model
replication set at $0.838$ \ci{0.793}{0.874}. None of the evaluated
proxies is clearly better than FLOPs. However, FLOPs is still below
the measured noise ceiling of $0.953$ \ci{0.922}{0.972}. A paired
bootstrap gives a gap of $0.07$ \ci{0.04}{0.11}; on the replication
set, the gap is $0.10$ \ci{0.06}{0.15} relative to its $0.939$ noise
ceiling. Thus, compute provides a strong ranking signal on Space~B,
but there is still measurable room between FLOPs and the reliability
of the ground-truth rankings.

Among the fixed proxies, \texttt{nwot} is closest to FLOPs, with
$\rho=0.864$ and an overlapping CI, but neither closes the gap to the
noise ceiling. The pre-registered one-sided Wilcoxon tests also give
no evidence that the evolved proxies outperform \#params at any
budget ($p\ge0.986$). A post-hoc rank-ordered querying analysis gives
a similar practical picture. A model within 0.25\,pts of the
best-of-200 is found after 13 evaluations using \texttt{nwot}, 18
using FLOPs, 35 using the evolved consensus, and 43 using \#params.
This result is descriptive rather than part of the pre-registered
comparison, but it shows that the strong rank correlations of FLOPs
and \texttt{nwot} also translate into efficient querying on this set.

The evolved formulas provide another view of the same behavior.
At $N{=}200$, 6/10 seeds independently converge to
$\sum_\ell\|W_\ell\|_1$, a simple weight-norm statistic. Its
consensus correlation, with CI \ci{0.663}{0.803}, overlaps that of
\#params. Rather than discovering a strongly speech-specific ranking
rule, the dominant evolved solution therefore appears to capture
mostly a size-related signal.

\subsection{The ordering of trivial statistics is family-dependent}
\label{ssec:hetero}
The strong FLOPs result on Space~B does not make the benchmark
self-defeating, because the strongest simple statistic depends on
the architecture family and is not known in advance. On Space~B, FLOPs beats
\#params with CI separation ($0.879$ \ci{0.837}{0.910} vs.\
$0.752$ \ci{0.677}{0.813}); on the Space-A test set the point ordering
\emph{reverses} (\#params $0.833$ \ci{0.674}{0.918} vs.\ FLOPs
$0.548$ \ci{0.323}{0.708}, marginally overlapping at $n{=}50$; on the pooled
250-architecture Space-A replication set the separation is decisive,
$0.821$ \ci{0.768}{0.862} vs.\ $0.538$ \ci{0.445}{0.623}).
Thus, which cheap statistic ranks architectures more reliably depends
on the architecture family and must be established from ground truth.
\begin{table}[t]
  \centering
  \footnotesize
  \renewcommand{\arraystretch}{0.78}

  \caption{\footnotesize Within-FLOPs-tercile Spearman on Space~B.
  Fixed: bootstrap 95\% CIs; evolved: $t$-based 95\% intervals over 10 seeds.}
  \label{tab:terciles}

  \resizebox{\columnwidth}{!}{%
  \setlength{\tabcolsep}{1pt}\scriptsize
  \begin{tabular}{lccc}
    \toprule
    Ranker & T1 (small) & T2 (mid) & T3 (large) \\
    \midrule
    FLOPs   & 0.81 \ci{0.69}{0.89} & 0.54 \ci{0.34}{0.68} & 0.51 \ci{0.31}{0.67} \\
    \texttt{nwot} & 0.69 \ci{0.52}{0.80} & 0.51 \ci{0.30}{0.68} & 0.53 \ci{0.34}{0.67} \\
    \#params & 0.69 \ci{0.48}{0.83} & 0.17 \ci{-0.06}{0.40} & 0.03 \ci{-0.21}{0.26} \\
    Evolved $N{=}50$  & 0.60 [0.54, 0.67] & 0.10 [0.06, 0.14] & 0.00 [$-$0.04, 0.04] \\
    Evolved $N{=}100$ & 0.59 [0.48, 0.70] & 0.12 [0.08, 0.16] & 0.00 [$-$0.04, 0.04] \\
    Evolved $N{=}200$ & 0.65 [0.63, 0.67] & 0.14 [0.11, 0.18] & 0.04 [0.01, 0.06] \\
    Evolved $N{=}300$ & 0.63 [0.62, 0.64] & 0.10 [0.08, 0.12] & 0.00 [$-$0.02, 0.03] \\
    \bottomrule
  \end{tabular}%
  }
\end{table}

\subsection{Beyond compute: weight magnitude loses signal,
activation diversity retains a small edge}
\label{ssec:terciles}
Stratifying Space~B by FLOPs terciles (Fig.~\ref{fig:curve}(b), Table~\ref{tab:terciles}) removes most between-bin capacity variation and asks what ranks \emph{within} a budget. The pattern is clearest in the mid and large terciles, where within-budget ranking is most relevant: \#params drops to 0.17 and
0.03, and the evolved weight-norm formulas drop with it
($\approx0.1$, $\approx0.0$), while \texttt{nwot} retains signal
(0.51, 0.53; CI-separated from \#params in T3). Thus, weight-magnitude statistics lose much of their ranking signal
within compute strata, while activation-pattern diversity retains it. A pre-registered partial Spearman correlation controlling for $\log_{10}(\mathrm{FLOPs})$ makes this exact and adds a sign: beyond compute, every weight-magnitude statistic is \emph{negatively} associated with accuracy on Space~B (\#params $-0.28$ \ci{-0.40}{-0.13}; synflow $-0.32$; evolved $N{=}200$ $-0.26\pm0.02$); in this grammar, at fixed
FLOPs, higher parameter count is associated with more temporal
striding, while \texttt{nwot} keeps a small positive residual ($+0.18$ \ci{+0.03}{+0.33}; $+0.15$ on the pooled replication; the batch-unstable \texttt{grasp} also shows $+0.20$ \ci{+0.05}{+0.32}). On Space~A the signs flip (\#params $+0.77$ \ci{+0.60}{+0.88}, \texttt{nwot} $-0.29$): what compute leaves unexplained is family-specific in sign, not only in size. Elite terminal usage shows the weight-norm attractor forming: raw gradient
terminals (8/10 vision-evolved elites) vanish by $N{=}200$, weight terminals rise to 8/10, and matched-noise terminals appear in 3/10.

\subsection{Cross-modality transfer, externally anchored}
\label{ssec:transfer}
Transfer depends strongly on target architecture family:
vision-evolved proxies score 0.82 on held-out NB201, 0.72
[0.66, 0.77] on A-test ($n{=}50$), and 0.46 on Space~B, while
speech-evolved ($N{=}200$) proxies score 0.76 / 0.82
[0.80, 0.85] / 0.74 on the same sets; A-test brackets are
95\% seed intervals. The NB201 value averages the 7/10 elites
whose terminals are available in the vision cache.
The 2D family transfers more like vision than the temporal family does,
so proxy transfer depends on architectural structure, not only on task
modality. A potential objection, that everything non-vision here is
self-made, is answered by NinaPro, scored with
NAS-Bench-Suite-Zero's own precomputed values on a benchmark we did
not build: on the same NB201 search space, FLOPs, \#params and
\texttt{nwot} fall from 0.75--0.78 on CIFAR-10 to $\approx0$
(FLOPs $-0.12$, \#params $-0.10$, \texttt{nwot} $0.01$; evolved
proxies cannot be scored, as no raw statistics exist), showing that
even fixed-ranker transfer can be modality-specific and that the
off-modality fragility is not an artifact of SC-ZCP-Bench.

\section{Conclusions and Future Work}
\label{sec:conclusion}
We introduced SC-ZCP-Bench, a seed-replicated speech ZC-proxy benchmark
with a measured test--retest noise ceiling, and studied the ground truth
needed for proxy specialization. Vision-evolved formulas transfer weakly
to TC-ResNet-style models (fixed \texttt{nwot} transfers at 0.864), while 50
in-domain architectures recover most of the gap and $N{=}300$ yields no
further resolved gain. The pre-registered evolved-vs-\#params test
nevertheless fails at every budget: on Space~B, FLOPs has the highest point estimate, its CI overlaps \texttt{nwot}'s,
and it remains $0.07$ \ci{0.04}{0.11} below the noise ceiling. The ordering of simple rankers is family-dependent, and the main findings replicate on 550 additional architectures sampled after the claims were fixed. Limitations are two architecture families, one dataset, and one frozen training recipe. Future work should improve size-orthogonal specialization and extend the benchmark to more speech tasks and architecture families.

\vfill\pagebreak

\bibliographystyle{IEEEbib}
\bibliography{reference}

\end{document}